%% file: main.tex
\pdfoutput=1
\documentclass[10pt,twocolumn,a4paper]{article}

\usepackage[T1]{fontenc}
\usepackage[utf8]{inputenc}
\usepackage{mathptmx}
\usepackage[margin=18mm,top=20mm,bottom=21mm,columnsep=7mm]{geometry}
\usepackage{microtype}
\usepackage{amsmath,amssymb,bm}
\usepackage{booktabs}
\usepackage{tabularx}
\usepackage{graphicx}
\usepackage{xcolor}
\usepackage{enumitem}
\usepackage[font=small,labelfont=bf,tableposition=top]{caption}
\usepackage{titlesec}
\usepackage{url}
\usepackage{tikz}
\usepackage{pgfplots}
\pgfplotsset{compat=1.18}
\usepgfplotslibrary{groupplots}
\usetikzlibrary{arrows.meta,positioning,fit,calc}
\usepackage[colorlinks=true,linkcolor=blue!55!black,citecolor=blue!55!black,urlcolor=blue!55!black]{hyperref}

\titleformat{\section}{\large\bfseries}{\thesection.}{0.5em}{}
\titleformat{\subsection}{\normalsize\bfseries}{\thesubsection.}{0.5em}{}
\titlespacing*{\section}{0pt}{10pt plus 2pt minus 2pt}{4pt plus 1pt minus 1pt}
\titlespacing*{\subsection}{0pt}{8pt plus 2pt minus 1pt}{3pt plus 1pt minus 1pt}
\setlist{noitemsep,topsep=2pt,parsep=1pt,partopsep=0pt,leftmargin=1.3em}

\newsavebox{\pipelinefigbox}

\title{\LARGE\bfseries HelpMum AfricanHealth Lingual: A 546-Hour Parallel Scripted Maternal and Child Health Speech Corpus for Four Nigerian Languages}

\author{%
  \textbf{Thanni Adewuyi$^{1,2}$, Lily Aimas-Love$^{1}$, Samuel Omolaiye$^{1}$, Abdulquddus Ajibade$^{1}$,}\\
  \textbf{Oluwasegun Oguntuase$^{1}$, Eniola Benson$^{1}$, Ruth Ijeoma$^{1}$, Ifeoma Nwabueze$^{1}$,}\\
  \textbf{Oluwafunke Akinbuwa$^{1}$, Oluwamayowa Owoo$^{1}$, Sandra Oko-oba$^{1}$, Ekene Achebe$^{1}$,}\\
  \textbf{Sylvia Essessien$^{1}$, Jeremiah Adepoju$^{1}$, AbdulQahhar Okenla$^{1}$, Chibike Aniagor$^{1}$,}\\
  \textbf{Nicholas Bature$^{1}$, Princess Emmanuella Anyanwu$^{1}$, Oluwadarasimi Oguntuase$^{1}$,}\\
  \textbf{Gerald Nweya$^{2}$, Abiodun Adereni$^{1}$}\\[4pt]
  \normalsize $^{1}$HelpMum Africa \quad $^{2}$University of Ibadan
}
\date{}

\begin{document}
\maketitle
\input{paper-body.tex}

\end{document}

%% file: paper-body.tex
\begin{abstract}
We introduce \emph{HelpMum AfricanHealth Lingual}, a parallel scripted speech corpus for maternal health, child health, and vaccination communication in four widely spoken Nigerian languages: Yoruba, Hausa, Igbo, and Nigerian Pidgin. The corpus comprises 200,000 utterances totaling 546.59 hours of 16\,kHz mono speech from 233 speakers, balanced at exactly 50,000 utterances per language (approximately 4.36 million whitespace-delimited tokens). Construction began with de-identified English healthcare texts drawn from clinical question banks, maternal-health guidelines, medical literature, electronic medical records, and chatbot conversations; 13 contracted female physicians and an internal physician team clinically reviewed 140,085 candidate sentences over ten working days, approving 106,637 English prompts. All four language teams followed a unified four-stage platform workflow---native translation, translation validation, speech recording, and recording validation---preserving native orthography and diacritic tone marks while linking every recording to its English source prompt. Deterministic audio auditing and parallel-first selection yield 49,980 four-language recording groups spanning 48,545 distinct English sentences. We establish matched-size speaker-disjoint ASR benchmarks by fine-tuning Whisper-small (244M parameters) and XLS-R-300M (300M parameters) separately per language under identical data splits and diacritic-preserving NFC scoring. Full-test word error rates (WER) range from 10.75\% to 13.98\% on Yoruba, Hausa, and Nigerian Pidgin, and from 40.27\% to 40.68\% on Igbo, with character error rates (CER) between 3.75\% and 13.34\%. Across all four languages, XLS-R achieves 11.2--24.2\% lower CER and 13--32$\times$ faster greedy decoding than Whisper, whereas Whisper attains statistically lower WER on Yoruba and Nigerian Pidgin. Restricting evaluation to strictly unseen scripts shifts WER by less than 0.9 percentage points across all eight models. We document full corpus characteristics, error-type decompositions, and training protocols to support reproducible healthcare speech research.
\end{abstract}


\section{Introduction}
Voice-enabled digital health tools---including vaccination reminder lines, prenatal screening assistants, triage chatbots, and clinician documentation aids---can expand maternal and child healthcare access across linguistically diverse regions where written literacy varies widely. In Nigeria, maternal and child health services operate daily across major indigenous languages and Nigerian Pidgin, requiring automatic speech recognition (ASR) systems that accurately capture both everyday local phrasing and domain-specific clinical expressions covering immunization schedules, danger signs in pregnancy, infant feeding, and postpartum care.

Despite rapid progress in multilingual speech modeling~\cite{radford2023,babu2022,pratap2024}, domain-matched speech data remain a primary bottleneck for African healthcare ASR. Broad multilingual corpora such as Common Voice~\cite{ardila2020} and FLEURS~\cite{conneau2023} expand language coverage, while studies of domain shift in self-supervised speech models confirm that target-domain supervision remains critical even after large-scale pretraining~\cite{hsu2021}. In clinical speech, AfriSpeech-200~\cite{olatunji2023} addresses African-accented English, yet no comparable multi-language scripted corpus links clinically reviewed maternal-health source texts to parallel spoken realizations across Yoruba, Hausa, Igbo, and Nigerian Pidgin with native orthography preserved.

Building a clinically grounded scripted corpus presents distinct challenges compared with general-domain read speech. Source sentences must be medically accurate, culturally appropriate, and free of personally identifiable information before translation begins. Translating clinical expressions into tonal and morphologically rich languages requires screened native translators, dedicated validators, and explicit preservation of tone marks and subdotted characters~\cite{orife2018,olusanya2026} so that lexical and grammatical distinctions remain intact. Finally, audio curation and benchmark design must enforce strict speaker disjointness, avoid silent truncation of longer utterances, and audit text recurrence across splits so evaluation reflects true generalization to unseen speakers and unseen scripts.

We present \emph{HelpMum AfricanHealth Lingual}, a 546.59-hour scripted maternal and child health speech corpus containing 200,000 utterances from 233 speakers across Yoruba, Hausa, Igbo, and Nigerian Pidgin (50,000 utterances per language). All four languages derive from a shared pool of 106,637 physician-approved English health sentences processed through the same four-stage translation, linguistic validation, recording, and recording-review workflow, yielding 49,980 four-language parallel recording groups.

This paper makes four contributions:
\begin{enumerate}
\item \textbf{Clinically grounded multilingual health corpus:} We document the construction and curation of 546.59 hours of 16\,kHz mono maternal and child health speech balanced at 50,000 utterances per language across Yoruba, Hausa, Igbo, and Nigerian Pidgin, preserving native orthography and linking each recording to its English clinical prompt.
\item \textbf{Transparent curation and parallel-structure audit:} We detail the physician review funnel (540,708 $\to$ 140,085 $\to$ 106,637 prompts), automated waveform auditing across 201,048 recordings, exact exclusion accounting, duration distributions, and parallel coverage (49,980 four-language groups across 48,545 distinct English sentences).
\item \textbf{Matched-size speaker-disjoint ASR benchmarks:} We train and release evaluation protocols for eight language-specific ASR models---fine-tuned Whisper-small (244M) and XLS-R-300M (300M)---on identical speaker-disjoint 70/10/20 partitions, reporting full-test and strictly unseen-script WER/CER with paired speaker-cluster 95\% bootstrap intervals and substitution/deletion/insertion (S/D/I) error breakdowns.
\item \textbf{Architecture comparison and error analysis:} We analyze complementary WER/CER behavior and decoding throughput between encoder--decoder and CTC architectures and highlight the pronounced Igbo recognition gap ($\sim$40\% WER; $\sim$90\% substitutions).
\end{enumerate}

\section{Related Work}
\begin{table*}[t]
\caption{Comparison of \emph{HelpMum AfricanHealth Lingual} with major multilingual, African, and clinical ASR speech corpora covering one or more of Yoruba (Yo), Hausa (Ha), Igbo (Ig), and Nigerian Pidgin (Pg).}
\label{tab:related-corpora}
\centering\footnotesize
\setlength{\tabcolsep}{3.5pt}
\begin{tabular}{lllllll}
\toprule
Corpus & Target Langs.\ & Domain & Style & Clinical Rev.\ & Parallel & Primary Focus\\
\midrule
Common Voice~\cite{ardila2020} & Yo, Ha, Ig (subset) & General & Read & No & No & Crowdsourced multilingual ASR\\
FLEURS~\cite{conneau2023} & Yo, Ha, Ig (102 tot.) & Wikipedia & Read & No & Yes & Few-shot multilingual eval.\\
MMS~\cite{pratap2024} & 1,000+ languages & Religious & Read & No & Partial & Massive-scale SSL / ASR / TTS\\
AfriSpeech-200~\cite{olatunji2023} & African English & Clinical + gen.\ & Read & Curated & No & Accented clinical English ASR\\
\`Ir\`oy\`inSpeech~\cite{ogunremi2024} & Yo & News, creative & Read & No & No & Yoruba ASR \& TTS\\
NaijaVoices~\cite{emezue2025} & Yo, Ha, Ig ($\sim$1.8k\,h) & General/cultural & Read & No & No & Large-scale multi-speaker ASR\\
WaZoBiaSpeech~\cite{adebara2026} & Yo, Ha, Ig, Pg & Multi-domain & Spont.\ & No & No & Spontaneous sociolinguistic ASR\\
NaijaS2ST~\cite{maltais2026} & Yo, Ha, Ig, Pg + En & Multi-domain & Read/trans.\ & No & Yes & Multi-accent speech translation\\
\midrule
\textbf{HelpMum AfricanHealth Lingual (ours)} & \textbf{Yo, Ha, Ig, Pg (547\,h)} & \textbf{Maternal health} & \textbf{Scripted} & \textbf{13+ MDs} & \textbf{49,980 grp} & \textbf{Parallel clinical health ASR}\\
\bottomrule
\end{tabular}
\end{table*}

Table~\ref{tab:related-corpora} situates \emph{HelpMum AfricanHealth Lingual} within the broader landscape of multilingual, Nigerian, and clinical speech corpora.

\textbf{Multilingual and self-supervised speech benchmarks.} Community-driven corpora such as Common Voice~\cite{ardila2020} and parallel evaluation suites such as FLEURS~\cite{conneau2023} (102 languages) have accelerated cross-lingual ASR benchmarking. At extreme scale, the Massively Multilingual Speech (MMS) project~\cite{pratap2024} combines religious-text recordings with wav2vec~2.0 self-supervised pretraining~\cite{baevski2020} to cover over 1,000 languages. While these resources establish broad acoustic representations, prior robustness analyses~\cite{hsu2021} show that domain mismatch between pretraining audio and specialized deployment settings degrades recognition substantially without targeted in-domain supervision.

\textbf{Nigerian-language speech resources.} Research on Nigerian speech technology has grown rapidly. Early work by Gauthier et al.~\cite{gauthier2016} examined data augmentation and vowel-duration modeling in Hausa and Wolof. For Yoruba, Orife~\cite{orife2018} highlighted the importance of diacritic restoration, \`Ir\`oy\`inSpeech~\cite{ogunremi2024} provided curated news and creative-writing speech for ASR and TTS, and recent analyses~\cite{olusanya2026,chen2026} demonstrated how tone and diacritic fidelity shape evaluation in African ASR. At larger scale, NaijaVoices~\cite{emezue2025} contributes roughly 1,800 hours from more than 5,000 speakers across Igbo, Hausa, and Yoruba, benchmarking Whisper, MMS, and XLS-R.

Two recent corpora span the exact four Nigerian languages studied here. WaZoBiaSpeech~\cite{adebara2026} emphasizes spontaneous speech and sociolinguistic variation across Hausa, Igbo, Nigerian Pidgin, and Yoruba, while NaijaS2ST~\cite{maltais2026} pairs these four languages with English for multi-accent speech-to-speech translation. These resources focus primarily on broad-domain spontaneous speech and translation, complementing the clinically reviewed, parallel scripted health design of \emph{HelpMum AfricanHealth Lingual}.

\textbf{Clinical and healthcare ASR in Africa.} AfriSpeech-200~\cite{olatunji2023} provides 200 hours of African-accented clinical and general-domain English speech, demonstrating substantial accuracy gains from domain-matched clinical data. \emph{HelpMum AfricanHealth Lingual} extends clinically reviewed healthcare speech resources from English into four major Nigerian languages, pairing physician-vetted maternal-health prompts with native-language translation, linguistic validation, and parallel spoken recordings.

\section{Corpus Construction and Curation}
Figure~\ref{fig:pipeline} illustrates the four-stage end-to-end pipeline from clinical English source curation through audio auditing and ASR benchmarking.

\input{fig_pipeline.tex}

\subsection{Source Texts and Clinical Review}
We assembled English source sentences covering maternal health, prenatal and postpartum care, child health, and routine vaccination from five source types: conversations with healthcare chatbot systems, electronic medical record (EMR) notes, medical literature, maternal-health guidelines, and clinician-developed question banks. Chatbot conversations and EMR material were de-identified prior to clinical review and translation in accordance with institutional terms of use and privacy policy.

Initial text cleaning and deduplication produced \textbf{540,708} English sentences. Applying a length filter of 4--25 words to remove fragments and overly long paragraphs yielded \textbf{140,085} candidate sentences for formal clinical review. Thirteen contracted female physicians worked alongside the collecting institution's internal physician team to evaluate every candidate for clinical relevance, medical accuracy, and communicative suitability. Reviewers classified sentences into five categories: \emph{valid}, \emph{incorrect}, \emph{off-domain}, \emph{duplicate}, or \emph{wrong language}. Daily quality assurance sampled each physician's annotations, returning batches with errors for correction before acceptance. Over ten working days, the clinical team cleared \textbf{106,637} English sentences (76.1\% approval rate), forming the shared clinical source pool for all four languages.

\subsection{Contributor Recruitment, Screening, and Training}
Contributors were recruited through a university partnership as well as university, language, and student networks. Screening evaluated native language proficiency and translation fidelity, with an additional Yoruba tone-marking assessment to verify accurate diacritic usage. Female voice contributors were screened for native accent clarity and recording quality.

Across the four languages, collection mobilized more than 359 annotators and 18 dedicated language validators:
\begin{itemize}
\item \textbf{Yoruba:} $>94$ annotators and 4 validators;
\item \textbf{Hausa:} $>85$ annotators and 4 validators;
\item \textbf{Igbo:} $100+$ annotators and 6 validators;
\item \textbf{Nigerian Pidgin:} $80+$ annotators and 4 validators.
\end{itemize}
Contributors carried out translation and speech recording tasks, whereas validators independently reviewed submissions. Structured onboarding guidance covered standard orthography, special-character keyboard setup, clinical terminology handling, quiet recording environments, microphone distance, natural speaking pace, and explicit validation criteria.

\subsection{Four-Stage Platform Workflow}
A custom web platform coordinated four sequential stages across all languages: (1)~translation, (2)~translation review, (3)~speech recording, and (4)~recording review. Contributors selected their assigned task, language, and dialect. During translation review, language validators inspected native-language renderings of the clinically approved English prompts and returned inaccurate or non-idiomatic translations for revision before they could enter the recording queue.

During speech recording, speakers read approved native-language translations directly through the platform, listened back to each utterance, and re-recorded clips containing background noise, hesitation, or mispronunciation. Validators then audited recordings for audio clarity, lexical accuracy, and consistency with the approved transcript, requesting corrections prior to acceptance. Throughout the pipeline, text preparation preserved native orthography---including Yoruba acute/grave tone marks and subdotted letters (\d{e}, \d{o}, \d{s}), Hausa hooked letters, and Igbo subdotted vowels---while retaining each recording's link to both its native transcript and its English source sentence.

\subsection{Automated Audio Auditing and Parallel Selection}
Before constructing the research release, we ran a full automated waveform audit over all \textbf{201,048} candidate recordings across the four languages. Every audio file was decoded in full and verified to be nonzero 16\,kHz mono PCM lasting at least 0.3 seconds with a unique decoded-PCM SHA-256 digest. Table~\ref{tab:curation} summarizes the exact automated exclusions.

\begin{table}[t]
\caption{Automated waveform audit and selection accounting across 201,048 candidate recordings. All 200,000 selected files have globally unique nonzero 16\,kHz mono PCM.}
\label{tab:curation}
\centering\scriptsize
\setlength{\tabcolsep}{3.5pt}
\begin{tabular}{lrrrrr}
\toprule
Audit Stage / Exclusion & Yo & Ha & Ig & Pg & Total\\
\midrule
All-zero (silent) waveform & 11 & 3 & 3 & 2 & 19\\
Duplicate decoded PCM & 0 & 4 & 0 & 1 & 5\\
Duration $<0.3$\,s & 0 & 0 & 1 & 1 & 2\\
Unavailable file (\texttt{NoSuchKey}) & 0 & 0 & 1 & 0 & 1\\
Prior CTC-alignment quarantine & 0 & 1 & 0 & 0 & 1\\
\midrule
Eligible after curation & 50,572 & 50,343 & 50,096 & 50,009 & 201,020\\
Selected balanced release & 50,000 & 50,000 & 50,000 & 50,000 & 200,000\\
\bottomrule
\end{tabular}
\end{table}

In total, automated curation removed only 28 flawed records (0.014\%): 19 silent all-zero waveforms, 5 duplicate decoded waveforms within language, 2 sub-0.3-second clips, 1 unavailable file, and 1 previously documented text--audio alignment error, leaving 201,020 eligible recordings. We then applied a deterministic selection rule (SHA-256 tie-breaking with seed label 42) that prioritized prompt base IDs represented with matching English text across all four languages before filling remaining per-language deficits to reach exactly \textbf{50,000} utterances per language. Cross-language duplicate decoded waveform checks confirmed \textbf{zero} cross-language audio duplicates across all 200,000 selected files. Recordings exceeding 30 seconds (34 files total) are retained in full with explicit duration flags rather than silently truncated. Note that while automated waveform checks supplement the human platform review, they do not independently re-certify every transcript.

\section{Corpus Characteristics}
Table~\ref{tab:corpus-full} and Figure~\ref{fig:duration-profile} summarize the scale, speaker composition, lexical diversity, and duration profile of \emph{HelpMum AfricanHealth Lingual}.

\begin{table*}[t]
\caption{Detailed \emph{HelpMum AfricanHealth Lingual} corpus statistics across all four languages. Global speakers (233) counts each speaker account once across languages, as some multilingual contributors recorded in more than one language.}
\label{tab:corpus-full}
\centering\footnotesize
\setlength{\tabcolsep}{4.5pt}
\begin{tabular}{lrrrrrrrrrr}
\toprule
Language & Utterances & Hours & Speakers & Tokens & Unique Texts & Min (s) & Med.\ (s) & P95 (s) & Max (s) & $>30$\,s\\
\midrule
Yoruba & 50,000 & 133.45 & 51 & 1,178,221 & 49,447 & 0.68 & 9.29 & 16.13 & 86.84 & 16\\
Hausa & 50,000 & 143.83 & 48 & 1,100,127 & 49,627 & 0.51 & 10.15 & 17.07 & 149.33 & 7\\
Igbo & 50,000 & 146.46 & 72 & 1,055,913 & 49,694 & 0.60 & 10.24 & 18.09 & 44.54 & 11\\
Nigerian Pidgin & 50,000 & 122.86 & 78 & 1,028,123 & 49,565 & 0.34 & 8.70 & 14.25 & 29.95 & 0\\
\midrule
\textbf{Total / Global} & \textbf{200,000} & \textbf{546.59} & \textbf{233} & \textbf{4,362,384} & --- & \textbf{0.34} & --- & --- & \textbf{149.33} & \textbf{34}\\
\bottomrule
\end{tabular}
\end{table*}

\begin{figure*}[t]\centering
\begin{tikzpicture}
\begin{groupplot}[group style={group size=2 by 1,horizontal sep=1.9cm},width=0.45\textwidth,height=3.9cm,tick label style={font=\scriptsize},label style={font=\footnotesize},title style={font=\small},grid=major,grid style={gray!15},axis lines*=left]
\nextgroupplot[title={Speech Hours and Speaker Counts},ybar,bar width=11pt,symbolic x coords={Yoruba,Hausa,Igbo,Pidgin},xtick=data,enlarge x limits=0.22,ymin=0,ymax=165,ylabel={Count / Hours},legend style={font=\scriptsize,at={(0.5,-0.25)},anchor=north,legend columns=2,draw=none}]
\addplot[fill=blue!45!cyan!65,draw=black] coordinates {(Yoruba,133.45) (Hausa,143.83) (Igbo,146.46) (Pidgin,122.86)};
\addlegendentry{Audio hours}
\addplot[fill=orange!75!yellow!75,draw=black] coordinates {(Yoruba,51) (Hausa,48) (Igbo,72) (Pidgin,78)};
\addlegendentry{Speakers}

\nextgroupplot[title={Utterance Duration Quantiles (Seconds)},ybar,bar width=8pt,symbolic x coords={Yoruba,Hausa,Igbo,Pidgin},xtick=data,enlarge x limits=0.22,ymin=0,ymax=21,ylabel={Duration (s)},legend style={font=\scriptsize,at={(0.5,-0.25)},anchor=north,legend columns=2,draw=none}]
\addplot[fill=teal!65,draw=black] coordinates {(Yoruba,9.29) (Hausa,10.15) (Igbo,10.24) (Pidgin,8.70)};
\addlegendentry{Median (P50)}
\addplot[fill=violet!60,draw=black] coordinates {(Yoruba,16.13) (Hausa,17.07) (Igbo,18.09) (Pidgin,14.25)};
\addlegendentry{95th percentile (P95)}
\end{groupplot}
\end{tikzpicture}
\caption{Language-level overview of \emph{HelpMum AfricanHealth Lingual}. Left: Balanced 50,000-utterance languages span 122.86--146.46 hours and 48--78 speakers per language (233 unique speakers globally). Right: Median (8.70--10.24\,s) and 95th-percentile (14.25--18.09\,s) utterance durations reflect full clinical sentences and explanations.}
\label{fig:duration-profile}
\end{figure*}

\textbf{Scale and lexical richness.} Equal utterance counts (50,000 per language) yield 546.59 hours of audio overall, ranging from 122.86 hours in Nigerian Pidgin to 146.46 hours in Igbo. Total transcript volume reaches 4,362,384 whitespace-delimited tokens (averaging 20.6--23.6 tokens per utterance across languages). Within each language, 98.9--99.4\% of transcripts are exact-string unique (49,447--49,694 unique native texts per 50,000 utterances), reflecting rich clinical sentence diversity rather than repetitive short commands.

\textbf{Parallel four-language structure.} Nearly the entire corpus forms a four-way parallel core: \textbf{49,980} four-language recording groups (99.96\% of all utterances per language) across a union of 50,054 prompt base IDs. These 49,980 groups correspond to \textbf{48,545} distinct exact English strings, because a subset of English clinical prompts appeared under multiple recording groups with distinct spoken realizations. This parallel linkage directly supports cross-lingual ASR comparison, clinical terminology alignment, speech-to-text translation, and multilingual synthesis research.

\textbf{Speaker distribution and duration profile.} Per-language speaker counts range from 48 (Hausa) and 51 (Yoruba) to 72 (Igbo) and 78 (Nigerian Pidgin). Because several multilingual contributors recorded in more than one language, the global count is 233 distinct speaker accounts across the four languages. Median utterance duration spans 8.70\,s (Nigerian Pidgin) to 10.24\,s (Igbo), with 95th percentiles between 14.25\,s and 18.09\,s. Only 34 recordings exceed 30 seconds (16 Yoruba, 7 Hausa, 11 Igbo, 0 Pidgin; maximum 149.33\,s in Hausa).

\section{ASR Benchmarks and Experimental Protocol}
\subsection{Speaker-Disjoint Partitions and Unseen-Script Audit}
We construct standardized approximately 70\% training, 10\% development, and 20\% test splits independently for each language. Speakers are sorted in descending order of utterance contribution (with deterministic SHA-256 tie-breaks, seed label 42) and assigned wholly to the partition with the largest remaining target-count deficit. This guarantees \textbf{zero} speaker overlap, \textbf{zero} recording-ID overlap, and \textbf{zero} prompt base-ID overlap across train, development, and test within every language (Table~\ref{tab:splits-full}).

\begin{table*}[t]
\caption{Speaker-disjoint 70/10/20 partitions prior to model-input constraints, together with text-recurrence audits and strictly unseen-script test subset sizes (both English and native texts absent from training after NFC/lowercase/whitespace normalization).}
\label{tab:splits-full}
\centering\footnotesize
\setlength{\tabcolsep}{3.6pt}
\begin{tabular}{lrrrrrrrrrrr}
\toprule
 & \multicolumn{3}{c}{Train (70\%)} & \multicolumn{3}{c}{Dev.\ (10\%)} & \multicolumn{3}{c}{Test (20\%)} & \multicolumn{2}{c}{Unseen-Text Audit}\\
\cmidrule(lr){2-4}\cmidrule(lr){5-7}\cmidrule(lr){8-10}\cmidrule(lr){11-12}
Language & Utts & Hrs & Spk & Utts & Hrs & Spk & Utts & Hrs & Spk & Nat./Eng.\ Ov.\ & Unseen Both\\
\midrule
Yoruba & 35,005 & 91.15 & 19 & 4,998 & 14.45 & 15 & 9,997 & 27.85 & 17 & 70 / 237 & 9,688 (96.9\%)\\
Hausa & 35,021 & 100.50 & 29 & 5,001 & 14.85 & 6 & 9,978 & 28.47 & 13 & 42 / 557 & 9,381 (94.0\%)\\
Igbo & 35,000 & 101.22 & 34 & 5,000 & 14.17 & 17 & 10,000 & 31.06 & 21 & 65 / 533 & 9,402 (94.0\%)\\
Nigerian Pidgin & 35,000 & 85.55 & 36 & 5,000 & 12.76 & 19 & 10,000 & 24.55 & 23 & 55 / 661 & 9,277 (92.8\%)\\
\bottomrule
\end{tabular}
\end{table*}

Because distinct prompt base IDs can occasionally share identical English or native text strings across speakers, we audit normalized text overlap (NFC, lowercasing, whitespace collapse, preserving punctuation and diacritics) between training and test. Across languages, only 42--70 native text types and 237--661 English text types recur between train and test. Removing every test utterance whose English \emph{or} native text appears in training yields strictly \textbf{unseen-text test subsets} retaining 92.8--96.9\% of full test recordings (9,688 Yoruba, 9,381 Hausa, 9,402 Igbo, and 9,277 Nigerian Pidgin utterances).

\subsection{Baseline Model Families and Fine-Tuning}
To compare representative encoder--decoder and self-supervised CTC paradigms at comparable parameter scale, we train eight language-specific models (4 languages $\times$ 2 families) on identical data partitions:
\begin{itemize}
\item \textbf{Whisper-small~\cite{radford2023} (244M nominal; 241.7M total / 240.6M trainable parameters):} Weakly supervised sequence-to-sequence Transformer (\texttt{openai/whisper-small}). Both encoder and decoder are fine-tuned. Yoruba (\texttt{<|yo|>}) and Hausa (\texttt{<|ha|>}) use pretrained language tokens; Igbo (\texttt{<|ig|>}) and Nigerian Pidgin (\texttt{<|pcm|>}) receive newly added language-conditioning tokens initialized from the mean of existing pretrained language embeddings.
\item \textbf{XLS-R-300M~\cite{babu2022} (300M nominal; 315.5M total / 311.3M trainable parameters):} Multilingual wav2vec~2.0~\cite{baevski2020} encoder (\texttt{facebook/wav2vec2-xls-r-300m}) paired with a freshly initialized character-level connectionist temporal classification (CTC)~\cite{graves2006} linear output head built strictly from training-split characters. All Transformer layers and the CTC head are fine-tuned while freezing the convolutional feature encoder.
\end{itemize}

Both model families train on the exact same eligible training recordings after applying shared 30-second audio, label-length, and CTC-alignment eligibility checks: \textbf{34,980} Yoruba, \textbf{35,008} Hausa, \textbf{34,984} Igbo, and \textbf{34,995} Nigerian Pidgin utterances (verified via identical SHA-256 recording-ID hashes across families). Optimization uses AdamW~\cite{loshchilov2019} with effective batch size 16, 10\% linear warmup, weight decay 0.01, BF16 mixed precision, and fixed seed 42, with peak learning rates of $2\times10^{-5}$ (Whisper) and $10^{-4}$ (XLS-R). Training runs up to 5 epochs on one NVIDIA A10G GPU per job, selecting the best checkpoint by development WER with early stopping after two non-improving epochs. Every trained model passed post-training parameter-update probes and save/reload greedy-decoding parity checks before test inference.

\subsection{Evaluation Protocol and Uncertainty}
Both model families use deterministic greedy decoding over \emph{all} test recordings (including clips $>30$\,s) and their complete unmodified references. Whisper uses native long-form decoding without previous-segment conditioning; XLS-R decodes long audio via 20-second chunks with 4-second boundary context on each side.

We report corpus-level WER and CER under one shared normalization pipeline: Unicode NFC composition, lowercasing, apostrophe canonicalization, punctuation-to-space conversion (retaining apostrophes), and whitespace collapse, while \textbf{strictly preserving all diacritics, tone marks, and language-specific letters}. CER counts NFC code-point edits (including spaces) against original references. Uncertainty for both absolute test scores and paired Whisper-minus-XLS-R differences is estimated with a paired speaker-cluster percentile bootstrap (2,000 resamples, RNG seed 42) over the 13--23 held-out test speakers per language~\cite{dror2018}. These intervals quantify test-speaker sampling uncertainty conditional on the fixed single-seed trained models; optimization variance across training seeds lies outside these intervals.

\section{Baseline Results and Error Analysis}

\begin{table*}[t]
\caption{Speaker-disjoint test WER and CER (\%) on full test sets (with 95\% speaker-cluster bootstrap CIs) and strictly unseen-text subsets, plus paired Whisper-minus-XLS-R 95\% CIs in percentage points (negative favors Whisper; positive favors XLS-R).}
\label{tab:baselines-full}
\centering\scriptsize
\setlength{\tabcolsep}{3.5pt}
\begin{tabular}{lcccccc}
\toprule
 & \multicolumn{2}{c}{Full Test WER [95\% CI]} & \multicolumn{2}{c}{Full Test CER [95\% CI]} & \multicolumn{2}{c}{Whisper $-$ XLS-R 95\% CI (pp)}\\
\cmidrule(lr){2-3}\cmidrule(lr){4-5}\cmidrule(lr){6-7}
Language (Unseen / Full) & Whisper-small & XLS-R-300M & Whisper-small & XLS-R-300M & $\Delta$ WER & $\Delta$ CER\\
\midrule
Yoruba (9,688 / 9,997) & \textbf{12.82} [10.46, 18.95] & 13.98 [11.92, 19.51] & 5.56 [4.36, 8.76] & \textbf{4.81} [3.76, 7.81] & $[-1.57, -0.35]$ & $[+0.35, +1.25]$\\
\quad \emph{Unseen-text subset} & \emph{12.83} & \emph{13.98} & \emph{5.57} & \emph{4.79} & --- & ---\\
Hausa (9,381 / 9,978) & 13.42 [10.76, 16.45] & \textbf{12.61} [10.40, 14.97] & 4.95 [3.61, 6.55] & \textbf{3.75} [2.95, 4.66] & $[-0.16, +1.86]$ & $[+0.52, +2.00]$\\
\quad \emph{Unseen-text subset} & \emph{13.31} & \emph{12.55} & \emph{4.84} & \emph{3.72} & --- & ---\\
Igbo (9,402 / 10,000) & \textbf{40.27} [33.73, 49.86] & 40.68 [36.79, 46.24] & 13.34 [10.03, 19.31] & \textbf{11.35} [9.82, 13.90] & $[-3.08, +3.55]$ & $[+0.16, +5.36]$\\
\quad \emph{Unseen-text subset} & \emph{39.39} & \emph{40.14} & \emph{12.90} & \emph{11.15} & --- & ---\\
Nigerian Pidgin (9,277 / 10,000) & \textbf{10.75} [9.65, 12.05] & 12.24 [11.26, 13.29] & 4.87 [4.22, 5.66] & \textbf{4.33} [3.93, 4.77] & $[-2.18, -0.67]$ & $[+0.04, +1.14]$\\
\quad \emph{Unseen-text subset} & \emph{10.85} & \emph{12.28} & \emph{4.94} & \emph{4.35} & --- & ---\\
\bottomrule
\end{tabular}
\end{table*}

\begin{figure*}[t]\centering
\begin{tikzpicture}
\begin{groupplot}[group style={group size=2 by 1,horizontal sep=1.9cm},width=0.45\textwidth,height=4.0cm,tick label style={font=\scriptsize},label style={font=\footnotesize},title style={font=\small},grid=major,grid style={gray!15},axis lines*=left]
\nextgroupplot[title={Full-Test WER and CER (\%)},ybar,bar width=6pt,symbolic x coords={Yoruba,Hausa,Igbo,Pidgin},xtick=data,enlarge x limits=0.22,ymin=0,ymax=47,ylabel={Error rate (\%)},legend style={font=\tiny,at={(0.5,-0.27)},anchor=north,legend columns=2,draw=none}]
\addplot[fill=blue!65!black!75,draw=black] coordinates {(Yoruba,12.82) (Hausa,13.42) (Igbo,40.27) (Pidgin,10.75)};
\addlegendentry{Whisper WER}
\addplot[fill=teal!75!black!70,draw=black] coordinates {(Yoruba,13.98) (Hausa,12.61) (Igbo,40.68) (Pidgin,12.24)};
\addlegendentry{XLS-R WER}
\addplot[fill=blue!25,draw=black] coordinates {(Yoruba,5.56) (Hausa,4.95) (Igbo,13.34) (Pidgin,4.87)};
\addlegendentry{Whisper CER}
\addplot[fill=teal!25,draw=black] coordinates {(Yoruba,4.81) (Hausa,3.75) (Igbo,11.35) (Pidgin,4.33)};
\addlegendentry{XLS-R CER}

\nextgroupplot[title={Word-Error Composition (\% of Word Edits)},ybar stacked,bar width=11pt,symbolic x coords={Yo-W,Yo-X,Ha-W,Ha-X,Ig-W,Ig-X,Pg-W,Pg-X},xtick=data,x tick label style={rotate=35,anchor=east,font=\tiny},enlarge x limits=0.10,ymin=0,ymax=105,ylabel={Share of word edits (\%)},legend style={font=\tiny,at={(0.5,-0.32)},anchor=north,legend columns=3,draw=none}]
\addplot[fill=orange!75,draw=black] coordinates {(Yo-W,71.6) (Yo-X,76.4) (Ha-W,70.0) (Ha-X,74.8) (Ig-W,89.1) (Ig-X,90.8) (Pg-W,76.6) (Pg-X,86.4)};
\addlegendentry{Substitutions}
\addplot[fill=red!60,draw=black] coordinates {(Yo-W,13.4) (Yo-X,14.2) (Ha-W,12.6) (Ha-X,15.3) (Ig-W,4.7) (Ig-X,5.6) (Pg-W,7.6) (Pg-X,7.5)};
\addlegendentry{Deletions}
\addplot[fill=blue!45,draw=black] coordinates {(Yo-W,15.1) (Yo-X,9.3) (Ha-W,17.4) (Ha-X,9.9) (Ig-W,6.2) (Ig-X,3.5) (Pg-W,15.8) (Pg-X,6.1)};
\addlegendentry{Insertions}
\end{groupplot}
\end{tikzpicture}
\caption{Left: Full speaker-disjoint test WER and CER across all four languages, highlighting complementary WER vs.\ CER rankings and the large Igbo gap. Right: Word-edit decomposition (W = Whisper-small, X = XLS-R-300M), showing XLS-R's lower insertion rates across all languages and the heavy substitution concentration in Igbo (89.1--90.8\%).}
\label{fig:wer-cer-sdi}
\end{figure*}

\subsection{Complementary WER and CER Rankings}
Table~\ref{tab:baselines-full} and Figure~\ref{fig:wer-cer-sdi} (left) show that relative model performance depends sharply on both language and evaluation granularity. On word error rate, Whisper-small significantly outperforms XLS-R-300M on Yoruba ($-1.16$\,pp; 95\% CI $[-1.57, -0.35]$) and Nigerian Pidgin ($-1.49$\,pp; 95\% CI $[-2.18, -0.67]$). On Hausa, XLS-R achieves lower WER by 0.81\,pp, while Whisper holds a 0.41\,pp edge on Igbo; both paired 95\% intervals cross zero ($[-0.16, +1.86]$ and $[-3.08, +3.55]$).

Character-level evaluation reverses the picture decisively: \textbf{XLS-R-300M achieves strictly lower CER in all four languages}, with every paired 95\% bootstrap CI strictly favoring XLS-R ($+0.35$ to $+1.25$\,pp Yoruba; $+0.52$ to $+2.00$\,pp Hausa; $+0.16$ to $+5.36$\,pp Igbo; $+0.04$ to $+1.14$\,pp Pidgin), corresponding to relative CER reductions of \textbf{13.5\%} (Yoruba), \textbf{24.2\%} (Hausa), \textbf{14.9\%} (Igbo), and \textbf{11.2\%} (Nigerian Pidgin).

\subsection{Word-Error Decomposition and Decoding Efficiency}
\begin{table}[t]
\caption{Full-test word-edit counts (Substitutions, Deletions, Insertions), edit shares (\%), and relative CER reduction of XLS-R vs.\ Whisper.}
\label{tab:sdi-breakdown}
\centering\scriptsize
\setlength{\tabcolsep}{2.6pt}
\begin{tabular}{llrrrrr}
\toprule
Lang.\ & Model & Ref.\ W & Sub.\ (\%) & Del.\ (\%) & Ins.\ (\%) & Rel.\ CER\\
\midrule
Yo & Whisper & 227,302 & 20,857 (71.6) & 3,897 (13.4) & 4,396 (15.1) & ---\\
 & XLS-R & 227,302 & 24,294 (76.4) & 4,525 (14.2) & 2,965 (9.3) & $-13.5\%$\\
Ha & Whisper & 219,390 & 20,613 (70.0) & 3,712 (12.6) & 5,125 (17.4) & ---\\
 & XLS-R & 219,390 & 20,696 (74.8) & 4,242 (15.3) & 2,735 (9.9) & $-24.2\%$\\
Ig & Whisper & 221,355 & 79,421 (89.1) & 4,167 (4.7) & 5,541 (6.2) & ---\\
 & XLS-R & 221,355 & 81,797 (90.8) & 5,055 (5.6) & 3,196 (3.5) & $-14.9\%$\\
Pg & Whisper & 209,717 & 17,285 (76.6) & 1,707 (7.6) & 3,559 (15.8) & ---\\
 & XLS-R & 209,717 & 22,181 (86.4) & 1,918 (7.5) & 1,567 (6.1) & $-11.2\%$\\
\bottomrule
\end{tabular}
\end{table}

Table~\ref{tab:sdi-breakdown} and Figure~\ref{fig:wer-cer-sdi} (right) explain the WER--CER divergence. Across all four languages, XLS-R produces markedly \textbf{fewer word insertions} (3.5--9.9\% of edits vs.\ 6.2--17.4\% for Whisper) while incurring more substitutions and deletions. Because autoregressive sequence-to-sequence models like Whisper enforce strong lexical priors, they often produce well-formed words when acoustic cues are clear (lowering WER on Yoruba and Pidgin), yet hallucinated or substituted whole words incur higher character edit distance. Conversely, character-level CTC models frequently recover most base characters of a word while missing a single diacritic or character boundary---incurring a full word substitution under strict WER while retaining low CER.

Decoding throughput reinforces this architectural contrast for practical healthcare deployment: on one NVIDIA A10G GPU, non-autoregressive XLS-R decoded the entire $\sim$10,000-clip test set in 226--263 seconds (3.8--4.4 minutes), whereas autoregressive Whisper-small required 2,939--7,825 seconds (0.82--2.17 hours)---\textbf{13--32$\times$ faster inference} for XLS-R.

\subsection{The Igbo Recognition Gap}
Igbo stands out sharply from the other three languages, with full-test WERs of \textbf{40.27\%} (Whisper) and \textbf{40.68\%} (XLS-R) versus 10.75--13.98\% across Yoruba, Hausa, and Nigerian Pidgin. Yet Igbo CER is proportionally much lower (13.34\% and 11.35\%), and \textbf{substitutions account for 89.1\% (Whisper) and 90.8\% (XLS-R)} of all Igbo word edits, with very low deletion (4.7--5.6\%) and insertion (3.5--6.2\%) rates.

This high-substitution / moderate-CER signature points directly to word-boundary, orthographic, or dialectal-realization variation (e.g., compound splitting, subdotted vowel/diacritic conventions, or regional Igbo phonetic variation across the 72 speakers) rather than acoustic failure or missed speech segments. Notably, Whisper's added Igbo language token cannot explain the gap on its own: Nigerian Pidgin used the exact same newly added token initialization yet achieved the lowest Whisper WER overall (10.75\%), and XLS-R (which uses no language tokens) exhibits virtually the same Igbo WER (40.68\%). Diagnosing the exact lexical and phonetic sources of Igbo substitutions with native Igbo linguists is a primary priority for future work.

\subsection{Generalization to Strictly Unseen Scripts}
Table~\ref{tab:baselines-full} confirms that benchmark performance is not driven by script memorization. Removing every test utterance whose English \emph{or} native transcript appeared anywhere in training changes WER by \textbf{less than 0.9\,pp} across all eight systems (largest shift: Whisper Igbo from 40.27\% to 39.39\%) and leaves every model ranking unchanged. Thus, the speaker-disjoint benchmark reflects genuine acoustic and lexical generalization within the maternal-health domain.

\section{Applications, Limitations, and Ethical Considerations}
\textbf{Research applications.} Beyond standard monolingual health-domain ASR, \emph{HelpMum AfricanHealth Lingual}'s 49,980 four-language parallel groups enable: (i)~controlled cross-lingual comparisons of orthographic complexity and acoustic modeling on identical clinical content; (ii)~multilingual pretraining and zero-shot or few-shot speech-to-text translation across Nigerian languages and English; (iii)~clinical named-entity and health-term accuracy auditing; and (iv)~scripted-to-spontaneous continual adaptation studies investigating how models initialized on structured clinical speech adapt to spontaneous patient conversations without forgetting clinical terminology.

\textbf{Limitations.} First, \emph{HelpMum AfricanHealth Lingual} consists of scripted speech recorded via a web platform rather than spontaneous clinical consultations; deployment in real clinics requires evaluating and adapting models on unscripted, noisy, and multi-speaker field recordings. Second, baseline experiments use a single training seed (seed 42) and greedy decoding without external language models; multi-seed variance and LM rescoring remain open. Third, speaker partitions rely on platform speaker accounts, which were not independently verified as unique physical individuals across languages. Fourth, although human validators reviewed translations and recordings and automated audits verified every waveform, automated curation does not independently re-certify every transcript.

\textbf{Ethical considerations and privacy.} Healthcare chatbot conversations and electronic medical record notes were de-identified prior to physician review and translation under institutional privacy and terms-of-use policies. All contributors were screened adults participating through structured recruitment channels. Complete contributor-consent documentation, ethics review records, and public release licensing will accompany public audio distribution.

\section{Conclusion}
\emph{HelpMum AfricanHealth Lingual} provides 546.59 hours of balanced, clinically grounded maternal and child health speech across Yoruba, Hausa, Igbo, and Nigerian Pidgin (200,000 utterances; 233 speakers; 49,980 four-language parallel groups). Eight matched-size speaker-disjoint ASR baselines establish rigorous reference benchmarks on both full test sets and strictly unseen scripts, revealing strong recognition on Yoruba, Hausa, and Nigerian Pidgin (10.75--13.98\% WER; 3.75--5.56\% CER), complementary WER vs.\ CER and speed tradeoffs between Whisper-small and XLS-R-300M, and a concentrated substitution challenge on Igbo ($\sim$40\% WER; $\sim$90\% substitutions) that motivates targeted linguistic error analysis.

\section*{Acknowledgments}
We thank the Gates Foundation, Masakhane, and the Laidir Foundation for funding this work. We gratefully acknowledge the HelpMum team and the Department of Linguistics and African Languages, University of Ibadan, for their partnership and linguistic support. We also thank the 13 contracted physicians and our internal clinical review team for medical vetting, as well as all translators, annotators, language validators, voice contributors, and project staff whose dedication made the construction of \emph{HelpMum AfricanHealth Lingual} possible.

%% file: fig_pipeline.tex
\begin{figure*}[t]
\centering
\definecolor{ink}{HTML}{263238}
\definecolor{cblue}{HTML}{82C7E8}
\definecolor{cpurple}{HTML}{B39DDB}
\definecolor{cpink}{HTML}{F09BB5}
\definecolor{cgreen}{HTML}{9FD79F}
\definecolor{cyellow}{HTML}{F8D774}
\definecolor{bgsoft}{HTML}{F7FAFC}
\definecolor{bgmint}{HTML}{F2FAF4}
\begin{lrbox}{\pipelinefigbox}%
\begin{tikzpicture}[
  font=\sffamily\footnotesize,
  >=Stealth,
  arr/.style={draw=ink, line width=0.85pt, ->},
  box/.style={draw=ink, line width=0.75pt, rounded corners=3pt, align=center, text=ink, inner sep=4pt},
  bblue/.style={box, fill=cblue},
  bpurple/.style={box, fill=cpurple},
  bpink/.style={box, fill=cpink},
  bgreen/.style={box, fill=cgreen},
  byellow/.style={box, fill=cyellow},
  panel/.style={draw=ink!70, dashed, line width=0.75pt, rounded corners=8pt, fill=bgsoft}
]
\node[font=\sffamily\bfseries\small, text=ink] at (2.15, 4.35) {(a) Clinical text curation};
\draw[panel] (0.0, 0.15) rectangle (4.30, 4.05);
\node[bblue, minimum width=3.70cm, minimum height=0.62cm] (src) at (2.15, 3.45) {De-identified English health texts\\[-1pt]{\scriptsize(chatbots, EMR, guidelines, literature)}};
\node[byellow, minimum width=3.70cm, minimum height=0.52cm] (dedup) at (2.15, 2.50) {Clean \& dedup: \textbf{540,708} sents\\[-1pt]{\scriptsize4--25 word filter: \textbf{140,085} candidates}};
\node[bpink, minimum width=3.70cm, minimum height=0.64cm] (clin) at (2.15, 1.48) {Physician review (13 + internal)\\[-1pt]{\scriptsize10 working days; daily QA sampling}};
\node[bgreen, minimum width=3.70cm, minimum height=0.50cm] (pool) at (2.15, 0.56) {\textbf{106,637} approved English prompts};
\draw[arr] (src.south) -- (dedup.north);
\draw[arr] (dedup.south) -- (clin.north);
\draw[arr] (clin.south) -- (pool.north);
\node[font=\sffamily\bfseries\small, text=ink] at (7.05, 4.35) {(b) Four-language platform workflow};
\draw[panel] (4.85, 0.15) rectangle (9.25, 4.05);
\node[font=\sffamily\scriptsize, text=ink] at (7.05, 3.76) {Yoruba, Hausa, Igbo, Nigerian Pidgin};
\node[bpurple, minimum width=3.75cm, minimum height=0.52cm] (tr) at (7.05, 3.22) {1.\ Native translation\\[-1pt]{\scriptsize($>359$ screened annotators; orthography)}};
\node[byellow, minimum width=3.75cm, minimum height=0.52cm] (trv) at (7.05, 2.38) {2.\ Translation validation\\[-1pt]{\scriptsize(18 language validators; revision loop)}};
\node[bblue, minimum width=3.75cm, minimum height=0.52cm] (rec) at (7.05, 1.54) {3.\ Reviewed speech recording\\[-1pt]{\scriptsize(233 speakers; noise/clarity self-check)}};
\node[bgreen, minimum width=3.75cm, minimum height=0.52cm] (recv) at (7.05, 0.70) {4.\ Recording validation\\[-1pt]{\scriptsize(clarity, accuracy \& alignment check)}};
\draw[arr] (tr.south) -- (trv.north);
\draw[arr] (trv.south) -- (rec.north);
\draw[arr] (rec.south) -- (recv.north);
\draw[arr] (4.30, 0.56) -- (4.58, 0.56) -- (4.58, 3.22) -- (4.85, 3.22);
\node[font=\sffamily\bfseries\small, text=ink] at (12.00, 4.35) {(c) Audio curation \& balanced corpus};
\draw[panel, fill=bgmint] (9.80, 0.15) rectangle (14.20, 4.05);
\node[byellow, minimum width=3.75cm, minimum height=0.60cm] (aud) at (12.00, 3.42) {Full waveform audit (\textbf{201,048})\\[-1pt]{\scriptsize remove silent, dup.\ PCM, $<0.3$\,s, errors}};
\node[bpurple, minimum width=3.75cm, minimum height=0.64cm] (sel) at (12.00, 2.40) {Balanced parallel selection\\[-1pt]{\scriptsize\textbf{49,980} 4-lang groups (48,545 Eng.\ sents)}};
\node[bgreen, minimum width=3.95cm, minimum height=0.72cm] (corp) at (12.00, 1.32) {{\scriptsize \textbf{HelpMum AfricanHealth Lingual}}\\[-1pt]{\scriptsize \textbf{200,000} utts $\cdot$ \textbf{546.59\,h} $\cdot$ \textbf{233} spk}\\[-1pt]{\scriptsize 50k/lang $\cdot$ 16\,kHz mono $\cdot$ 4.36M tokens}};
\node[box, fill=white, minimum width=3.75cm, minimum height=0.40cm, font=\sffamily\scriptsize] (longflag) at (12.00, 0.50) {34 clips $>30$\,s retained with explicit flags};
\draw[arr] (aud.south) -- (sel.north);
\draw[arr] (sel.south) -- (corp.north);
\draw[arr] (corp.south) -- (longflag.north);
\draw[arr] (9.25, 0.70) -- (9.52, 0.70) -- (9.52, 3.42) -- (9.80, 3.42);
\node[font=\sffamily\bfseries\small, text=ink] at (16.45, 4.35) {(d) ASR benchmarks};
\draw[panel] (14.75, 0.15) rectangle (18.15, 4.05);
\node[bblue, minimum width=2.85cm, minimum height=0.68cm] (spl) at (16.45, 3.38) {Speaker-disjoint splits\\[-1pt]{\scriptsize 70 / 10 / 20\% per lang}\\[-1pt]{\scriptsize + unseen-script subsets}};
\node[bpink, minimum width=2.85cm, minimum height=0.68cm] (mod) at (16.45, 2.24) {8 fine-tuned baselines\\[-1pt]{\scriptsize Whisper-small (244M)}\\[-1pt]{\scriptsize XLS-R-300M (CTC)}};
\node[bgreen, minimum width=2.85cm, minimum height=0.80cm] (evl) at (16.45, 1.00) {Diacritic-preserving eval\\[-1pt]{\scriptsize Full-recording WER/CER}\\[-1pt]{\scriptsize S/D/I + speaker bootstrap}};
\draw[arr] (spl.south) -- (mod.north);
\draw[arr] (mod.south) -- (evl.north);
\draw[arr] (14.20, 1.32) -- (14.48, 1.32) -- (14.48, 3.38) -- (14.75, 3.38);
\end{tikzpicture}%
\end{lrbox}%
\resizebox{\textwidth}{!}{\usebox{\pipelinefigbox}}
\caption{End-to-end construction, curation, and benchmarking pipeline for \emph{HelpMum AfricanHealth Lingual}. Clinically reviewed English health sentences (a) feed a unified four-stage translation, validation, recording, and recording-review platform across Yoruba, Hausa, Igbo, and Nigerian Pidgin (b). Automated waveform auditing and parallel-first selection yield 50,000 verified utterances per language (c), evaluated with speaker-disjoint Whisper-small and XLS-R-300M ASR baselines on full and unseen-script test sets (d).}
\label{fig:pipeline}
\end{figure*}